%% file: main.tex
\documentclass[10pt,twocolumn,letterpaper]{article}

\usepackage[pagenumbers]{cvpr}

\input{preamble}

\definecolor{cvprblue}{rgb}{0.21,0.49,0.74}
\usepackage[pagebackref,breaklinks,colorlinks,allcolors=cvprblue]{hyperref}

\title{XRetarget: Cross-Robot Humanoid Motion Retargeting via Transfer of Link Orientations and Foot-Contact Timing}

\author{Yu Du$^{1}$ \quad Huaijin Pi$^{2}$ \quad Peng Zhang$^{1}$ \quad Renjiao Yi$^{1}$ \quad Ruizhen Hu$^{3}$ \quad Shanshan Li$^{1*}$ \quad Kai Xu$^{4*}$\\
$^{1}$National University of Defense Technology \quad $^{2}$The University of Hong Kong\\
$^{3}$Shenzhen University \quad $^{4}$Chinese Academy of Sciences\\
{\small $^{*}$Corresponding authors}\\[0.35em]
{\small Project page: \url{https://sakuborder.github.io/XRetarget/}}
}

\begin{document}
\twocolumn[{
\renewcommand\twocolumn[1][]{#1}
\maketitle
\input{fig/teaser}
\vspace{1em}
}]
\input{sec/0_abstract}
\input{sec/1_introduction}
\input{sec/2_related_work}
\input{sec/3_method}
\input{sec/4_experiments}
\input{sec/5_conclusion}

{
    \small
    \bibliographystyle{ieeenat_fullname}
    \bibliography{main}
}

\end{document}

%% file: preamble.tex
\usepackage{makecell}
\usepackage{needspace}
\usepackage{tabularx,array}

%% file: fig/teaser.tex
\begin{center}
\includegraphics[width=\linewidth]{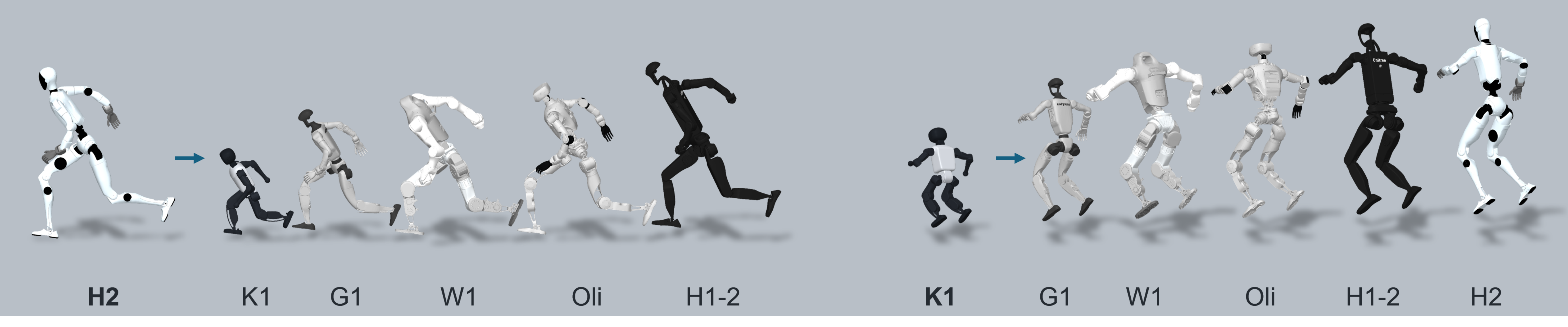}
\captionof{figure}{\textbf{Robot-to-robot motion retargeting.}
XRetarget transfers motions between humanoid robots with different body proportions and kinematic structures.
We show motions from H2 (left) and K1 (right) retargeted to each of the other five robots.}
\label{fig:teaser}
\vspace{-1mm}
\end{center}

%% file: sec/0_abstract.tex
\begin{abstract}
Robot-to-robot motion retargeting adapts existing humanoid motions to robots with different body proportions and kinematic structures.
Existing methods typically scale source keypoint positions by the relative robot sizes and fit the target pose to them through inverse kinematics.
However, these positions depend on the source robot's link lengths and proportions, so fitting them can conflict with the target's geometric constraints, causing ground penetration and self-collision.
Our key insight is that link orientations provide posture references, while geometric constraints guide how these references are realized on the target robot.
Based on this insight, we introduce XRetarget, an orientation-based method for robot-to-robot motion retargeting.
Specifically, we transfer link orientations and foot-contact timing to preserve the source posture and support pattern.
These references are fitted by trajectory optimization under hard ground-clearance, self-collision, and joint-limit constraints, allowing link positions and footholds to adapt to the target robot.
Across 1020 transfers among six humanoid robots, XRetarget improves geometric validity over five baselines, reduces foot skating, and achieves the lowest root-relative body-position error against Unitree's curated references.
 We further evaluate motions retargeted from different robots by training tracking policies and deploying them on a physical Unitree G1, demonstrating the generality and effectiveness of our method.
\end{abstract}

%% file: sec/1_introduction.tex
\section{Introduction}
\label{sec:intro}

Diverse whole-body motion data supports the development of humanoid motion tracking policies and emerging cross-embodiment foundation models~\cite{liao2026beyondmimic,zhang2026xwbc}.
Existing robot motion datasets and libraries are often constructed by retargeting human motions to a particular humanoid and subsequently applying robot-specific processing or refinement~\cite{araujo2026retargeting,yang2026omniretarget}.
Each dataset is thus tied to one robot, yet its motions can serve as sources of reference motions for other robots even when the original human motions are unavailable.
Rollouts of robot policies provide a further source of such motions.
We therefore study robot-to-robot motion retargeting, which adapts a source robot motion to a target robot.
Given both robot models, we aim to preserve the source motion characteristics while satisfying the target's geometric and joint-limit constraints (\cref{fig:teaser}).

Retargeting a motion between humanoid robots is challenging because the robots differ in body proportions, kinematic structures, and joint limits.
Existing methods first scale the source robot's keypoint positions according to the relative sizes of the two robots, and then fit the target robot's pose to these scaled positions through inverse kinematics (IK)~\cite{araujo2026retargeting,robot_retargeter,human_humanoid_tools2026}, an intermediate human body model~\cite{alhafez2023b}, or a diffusion model~\cite{cao2026multi}.
However, keypoint positions depend on the source robot's link lengths and proportions, so scaled source positions may not be compatible with the target's morphology.
Fitting these position targets can therefore conflict with the target robot's geometric constraints, leading to ground penetration and self-collision.

Our core insight is that link orientations provide posture references for most body parts, while geometric and joint-limit constraints guide how these references are realized on the target robot.
Based on this insight, we introduce XRetarget, an orientation-based method for robot-to-robot motion retargeting.
Specifically, we fit corresponding link orientations relative to a calibration pose while allowing link positions to adapt to the target's body proportions.
For body parts involved in contact, such as the feet, the relevant spatial requirement is to preserve the contact relationship rather than match a source-derived position.
We therefore transfer foot-contact timing to encourage ground support without fixing footholds.
We also scale root displacements by the height ratio to preserve overall travel.
These references are fitted through trajectory optimization under hard ground-clearance, self-collision, and joint-limit constraints.
We solve the optimization over overlapping windows, blend the solutions for temporal continuity, and repair remaining constraint violations.

We evaluate XRetarget on 1020 full-sequence transfers among six humanoid robots with a single set of parameters.
XRetarget produces 1017 valid sequences, while the best of five baselines produces 538.
It also reduces foot skating and achieves the lowest body position error with respect to Unitree's curated references.
Our ablation supports using link orientations as posture references: under the same hard constraints, replacing them with keypoint position targets increases constraint violations and no longer retains the source posture.
Moreover, tracking policies trained on XRetarget references achieve the highest success rates under domain randomization among the retargeted references on G1 and H1-2.
We further deploy policies trained on motions transferred from H1-2 (1.79\,m) and K1 (0.93\,m) on a physical G1.

Our contributions are:
\begin{itemize}
\item We propose an orientation-based formulation for robot-to-robot motion retargeting, which uses link orientations and foot-contact timing as references instead of source-derived keypoint positions.
\item We develop a trajectory optimization pipeline that fits these references under hard ground-clearance, self-collision, and joint-limit constraints, and handles full sequences through overlapping windows and constraint repair.
\item Experiments on 1020 full-sequence transfers among six humanoid robots show that XRetarget produces 1017 valid sequences, compared with 538 for the best baseline. Its references also support motion tracking policies in simulation and on a physical G1.
\end{itemize}

%% file: sec/2_related_work.tex
\section{Related Work}
\label{sec:related}

\paragraph{Human-to-robot retargeting.}
The PHC pipeline fits keypoint positions from a robot-adapted human body model~\cite{Luo2023PerpetualHC}, GMR matches scaled keypoint positions and link orientations through IK~\cite{araujo2026retargeting}, and UMR matches point positions, surface orientations, and contact maps through learned dense correspondences~\cite{cao2026unified}.
PriMoRetarget orders objectives in a priority hierarchy~\cite{ioannidis2026primoretarget}, and ReActor adapts motion references jointly with a tracking policy~\cite{muller2026reactor}.
OmniRetarget minimizes interaction-mesh deformation~\cite{ho2010spatial} under hard collision, joint-limit, and foot-sticking constraints, solving poses sequentially~\cite{yang2026omniretarget}.
In contrast, XRetarget takes a robot source, optimizes over temporal windows, and transfers only foot-contact timing.

\paragraph{Robot-to-robot retargeting.}
LocoMuJoCo retargets through an SMPL-H body fitted to each robot~\cite{alhafez2023b}, robot\_retargeter and the IK pipeline of HHTools fit source keypoint positions and orientations~\cite{robot_retargeter,human_humanoid_tools2026}, and MERD guides a diffusion model with scaled keypoint positions and velocities~\cite{cao2026multi}.
Cross-embodiment control methods instead share or adapt tracking policies across robots~\cite{zhang2026xwbc,lan2026trace,yang2026any2any}.
These retargeting methods retain keypoint position targets, whereas XRetarget matches posture through link orientations alone.

\paragraph{Orientation-based retargeting.}
Gleicher observes that joint angles can be reused across limb lengths under a shared kinematic parameterization, while root translation and footplants need adaptation~\cite{gleicher1998retargetting}.
Later methods add end-effector tracking~\cite{choi2000online}, contact objectives~\cite{villegas2021contact}, or learned skeleton mappings~\cite{villegas2018neural,aberman2020skeleton}.
Joint angles do not transfer across different parameterizations, but link orientations can be mapped through frame calibration.
For online teleoperation, Darvish~\etal~transfer link orientations through a fixed calibration and velocity-level IK~\cite{darvish2019whole}, and SEW-Mimic aligns limb directions and wrist orientation in closed form~\cite{kong2026closed}.
In contrast, XRetarget fits calibration-relative link orientations and foot-contact timing offline over temporal windows, under hard ground-clearance, self-collision, and joint-limit constraints.

%% file: sec/3_method.tex
\section{Method}
\label{sec:method}
\input{fig/pipeline}

\subsection{Overview}
\label{sec:overview}

Given source and target robot models $S$ and $T$, we retarget an $N$-frame source motion $q^S_{1:N}$ to a target motion $q^T_{1:N}$.
XRetarget uses calibration-relative link orientations as posture references and transfers source foot-contact timing to preserve foot support, allowing link positions to adapt under the target's geometric and joint-limit constraints.

As shown in \cref{fig:pipeline}, we first transfer link orientations, root displacements, and foot-contact timing through a semantic skeleton shared by the two robots (\cref{sec:transfer}).
We then formulate a constrained trajectory optimization problem to fit these references (\cref{sec:resolve}).
Finally, we solve this problem over overlapping temporal windows and repair remaining constraint violations (\cref{sec:assembly}).

\subsection{Pose Transfer}
\label{sec:transfer}
To derive motion references for the target robot from the source motion, we first build a semantic skeleton that relates the two robots.
Through this skeleton, we transfer link orientations and root displacements, and record the source foot-contact timing.

\paragraph{Semantic skeleton and calibration.}
The source and target robots can differ in body proportions, joint counts, and joint axes, so we transfer motion through corresponding body parts and solve for the target's own joint angles.
Specifically, we establish 14 semantic link correspondences by body-part role, without requiring a correspondence for every actuated joint.
The hierarchy of these links defines a rooted semantic skeleton, in which each node $i$ carries a link orientation and a keypoint, and $\pi(i)$ denotes its parent.
To relate corresponding nodes across the two robots, we calibrate both in a standing T-pose under the same world-axis convention~\cite{darvish2019whole,araujo2026retargeting}.
Forward kinematics in this calibration pose gives the calibration geometry of each robot $A\in\{S,T\}$: keypoint positions $p_i^{A,c}$, link orientations $C_i^A$, and height $h_A$.

\paragraph{Link orientations.}
Given such correspondences, existing methods scale the source keypoint positions and fit the target robot to them through IK~\cite{araujo2026retargeting,robot_retargeter,human_humanoid_tools2026}.
In contrast, we use link orientations as the posture references, so we transfer them first.
Corresponding links can follow different local frame conventions on the two robots, so their absolute orientations are not directly comparable.
We therefore transfer each link's rotation relative to its calibration orientation:
\begin{equation}
\begin{aligned}
D_i(t)&=R_i^S(t)(C_i^S)^\top,\\
\bar R_i^T(t)&=D_i(t)C_i^T,
\end{aligned}
\label{eq:orientation_transfer}
\end{equation}
where $R_i^S(t)$ is the world orientation of source link $i$.
The link-orientation reference $\bar R_i^T(t)$ is used in both IK initialization and trajectory optimization.

For IK initialization, we also reconstruct a reference skeleton, \ie, the semantic skeleton posed with the target's calibration geometry under the transferred rotations.
Starting from the root, we traverse the skeleton from parents to children and place each node by rotating the target's calibration bone with its parent link:
\begin{equation}
\bar p_i^T(t)=\bar p_{\pi(i)}^T(t)+D_{\pi(i)}(t)\,(p_i^{T,c}-p_{\pi(i)}^{T,c}).
\label{eq:semantic_positions}
\end{equation}
For a bone that moves relative to its parent link, \eg, across a waist joint, we take its direction from the source bone and its length from the target; the supplementary material gives the general form.
Corresponding links share a calibration-relative rotation reference, while different bone lengths place the nodes at different positions (\cref{fig:pipeline}b).

\paragraph{Root displacement.}
The link-orientation references specify the posture but not where the robot travels.
We therefore also transfer root displacements, which preserve the overall travel and anchor the reference skeleton in world space.
As in previous methods~\cite{araujo2026retargeting,yang2026omniretarget}, we scale the source root displacements by the target-to-source height ratio:
\begin{equation}
\bar d^T(t)=\frac{h_T}{h_S}\big(p^S_{\mathrm{root}}(t+1)-p^S_{\mathrm{root}}(t)\big),
\label{eq:root_transfer}
\end{equation}
where $p^S_{\mathrm{root}}(t)$ is the source root translation.
The root-translation reference $\bar p^T_{\mathrm{root}}(t)$ accumulates these displacements horizontally.
Its height is the target standing root height plus the scaled deviation of the source root from its standing height.

\paragraph{Foot-contact timing.}
Neither link orientations nor root displacements determine when each foot supports the body.
We finally transfer foot-contact timing to preserve this property, which is emphasized in contact-aware retargeting~\cite{gleicher1998retargetting,kovar2002footskate,villegas2021contact}.
We detect the contact frames $\mathcal F_j$ of each source sole point $j$ from its height and speed, and transfer them to the corresponding target sole point.
These frames provide the timing for the support term in \cref{sec:resolve}.

\subsection{Constrained Trajectory Optimization}
\label{sec:resolve}

We optimize the target motion $q^T_{1:N}$ to fit the transferred motion references under the target robot's geometric and joint-limit constraints.
Each configuration $q^T_t$ comprises a root translation, a root orientation, and actuated joint angles $\theta^T_t$.
Specifically, we solve
\begin{equation}
\begin{aligned}
\min_{q^T_{1:N}}\quad
& E_{\mathrm{rot}}+E_{\mathrm{root}}+E_{\mathrm{sup}}+E_{\mathrm{reg}}\\
\text{s.t.}\quad
& \text{ground clearance, self-collision avoidance},\\
& \text{joint position and velocity limits}.
\end{aligned}
\label{eq:opt}
\end{equation}
Here, $E_{\mathrm{rot}}$ and $E_{\mathrm{root}}$ fit the link-orientation and root-displacement references, $E_{\mathrm{sup}}$ preserves foot support, and $E_{\mathrm{reg}}$ regularizes the correction from the IK initialization.

\paragraph{Orientation and root displacement.}
To retain the source posture, the orientation energy $E_{\mathrm{rot}}$ sums squared rotation-vector residuals
\begin{equation}
r_i^{\mathrm{rot}}(t)=\log\!\big(\bar R_i^T(t)R_i^T(q_t^T)^\top\big),
\label{eq:rot}
\end{equation}
where $R_i^T(q_t^T)$ is the target link's world orientation and $\log$ maps a rotation to its rotation vector.
To preserve the overall travel, the root energy $E_{\mathrm{root}}$ fits the displacements $\bar d^T(t)$, penalizes root-translation second differences, and weakly tracks the root-translation reference $\bar p^T_{\mathrm{root}}(t)$, at $10^{-6}$ times the displacement weight, to limit drift.

\paragraph{Foot support.}
To preserve the source support pattern, we encourage the corresponding target sole points to remain on the ground and avoid horizontal sliding during the transferred contact frames.
Let $p_j(q^T_t)$ be the world position of target sole point $j$, with horizontal components $p_j^{xy}(q^T_t)$ and vertical component $p_j^z(q^T_t)$, and let $g_T$ denote the target ground height.
For $t\in\mathcal F_j$, the height residual is
\begin{equation}
r_j^{\mathrm{height}}(t)=p_j^z(q^T_t)-g_T.
\label{eq:support_height}
\end{equation}
For horizontal sticking, we divide the contact frames of each source sole point into segments $\mathcal J$ over which the point remains approximately stationary, using the criteria in the supplementary material.
For each $t\in\mathcal J$, we use
\begin{equation}
\begin{aligned}
r_{j,\mathcal J}^{\mathrm{stick}}(t)&=p_j^{xy}(q^T_t)-c_{j,\mathcal J},\\
c_{j,\mathcal J}&=\frac{1}{|\mathcal J|}\sum_{u\in\mathcal J}p_j^{xy}(q^T_u).
\end{aligned}
\label{eq:support_sticking}
\end{equation}
The support energy $E_{\mathrm{sup}}$ sums the squared height and sticking residuals.
Because the segment mean depends on the optimized trajectory, this energy encourages contact without fixing the target foothold.

\paragraph{Target constraints.}
The energy terms above specify what to preserve from the source motion, but they do not ensure that the result respects the target's geometry and joint limits.
We therefore impose ground clearance, self-collision avoidance, and joint position and velocity limits as hard constraints in \cref{eq:opt}.
Ground and self-collision constraints use signed distances of the target's convex collision geometry, excluding predefined permitted-contact pairs.
Joint angles obey the target position limits and $|\theta^T_{t+1,k}-\theta^T_{t,k}|\le v_k\Delta t$, where $k$ indexes an actuated target joint, $v_k$ is its nominal velocity limit, and $\Delta t$ is the frame interval.
The supplementary material lists the permitted-contact pairs, the complete formula of $E_{\mathrm{root}}$, and the residual scales of all energy terms, which are shared across robots.

\paragraph{Correction regularization.}
To allow constraint-driven adjustments without abrupt changes across frames, we regularize the correction from an initial target motion $q^{T,0}_{1:N}$~\cite{gleicher1998retargetting}.
Let $\delta q_t=q_t^T\ominus q_t^{T,0}$ denote this correction, where $\ominus$ subtracts root translations and joint angles and takes the rotation vector between root orientations.
Its root-translation components are normalized by $h_T$.
We penalize its second difference,
\begin{equation}
r^{\mathrm{reg}}(t)=\delta q_{t+1}-2\delta q_t+\delta q_{t-1},
\label{eq:correction_reg}
\end{equation}
for $t=2,\ldots,N-1$.
The regularization energy $E_{\mathrm{reg}}$ sums these squared residuals, favoring smooth corrections.

This formulation preserves posture, travel, and support cues while allowing link positions to adapt to the target robot without source-derived keypoint position targets.

\paragraph{Initialization.}
The initial target motion $q^{T,0}_{1:N}$ serves as the basis of $E_{\mathrm{reg}}$ and the starting point of trajectory optimization.
We obtain it from the reference skeleton of \cref{sec:transfer}.
Its nodes are placed using the target's calibration geometry and transferred rotations, but the resulting skeleton need not be exactly realizable by the target's articulated joints and limits.
We therefore solve a full-body IK problem for each frame, jointly fitting its link orientations, node positions, limb relations, and root translation, subject to joint position limits.
The limb relations, six relative vectors among the hands, chest, shoulders, and ankles, preserve the placement of the hands and feet relative to the body.
The reconstructed node positions are used only for IK initialization and are not tracked in the subsequent trajectory objective.
The supplementary material gives the complete IK objective and the semantic skeleton of each robot.

\subsection{Windowed Optimization and Repair}
\label{sec:assembly}

We solve \cref{eq:opt} with a sequential quadratic programming (SQP) solver.
Since a full motion makes this problem large, we split it into overlapping temporal windows that are solved in parallel and then blended.
Finally, we repair the few constraint violations that remain.

\paragraph{Solver.}
The nonlinear kinematics and signed-distance constraints make \cref{eq:opt} a nonconvex trajectory optimization problem.
We therefore solve it using SQP~\cite{nocedal2006numerical}, starting from the initial target motion $q^{T,0}_{1:N}$.
Since this initial motion may violate the constraints, the linearized ground, self-collision, and joint-velocity constraints use slack variables with an $\ell_1$ penalty, which allows temporary violations during optimization.
Joint position limits are enforced as bounds at every iteration.

\paragraph{Windowed solving.}
To bound the size of each subproblem and solve the subproblems in parallel, we divide the motion into 180-frame windows $\mathcal W$ with 30-frame overlaps.
Each subproblem solves \cref{eq:opt} for $q^T_{\mathcal W}=\{q_t^T\}_{t\in\mathcal W}$, using only the residuals and constraints within that window.
Each window also constructs its own references and initial target motion from its source frames.
Its root-translation reference starts from the horizontal origin at its first frame, so adjacent window solutions differ by a horizontal offset.
We therefore align their horizontal root translations using the mean offset over the overlap.
We then blend the overlapping frames to obtain a continuous motion, with smoothstep weights for root translations and joint angles and spherical interpolation for root orientations.

\paragraph{Repair.}
Blending does not enforce the target constraints, and individual window solutions may retain nonzero slacks.
We therefore check the blended motion and re-optimize short intervals around the remaining geometric and joint-velocity violations, keeping their boundary frames fixed so that the rest of the motion is unchanged.
The supplementary material gives the solver, blending, and repair details.

%% file: fig/pipeline.tex
\begin{figure*}[t]
\centering
\includegraphics[width=\linewidth]{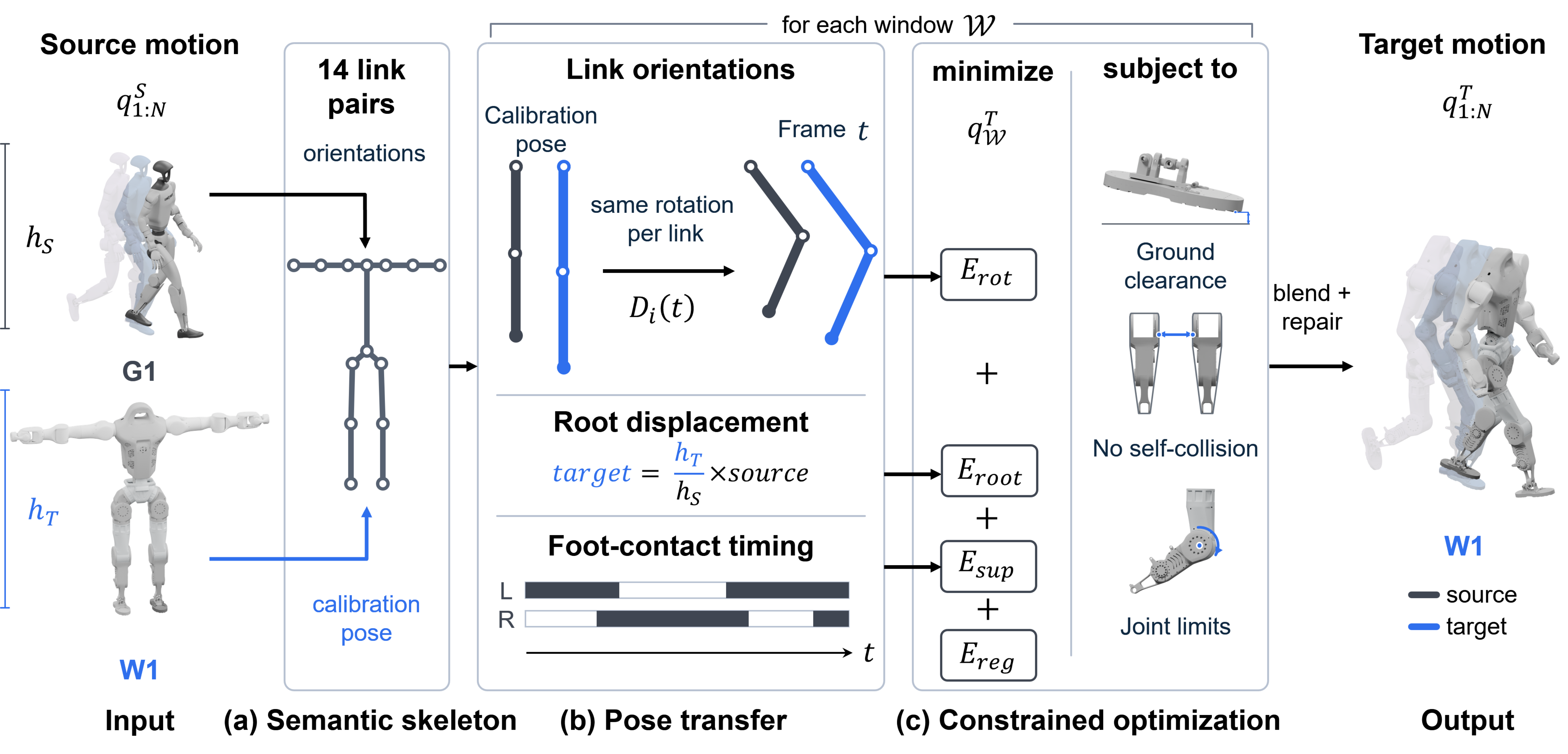}
\caption{\textbf{Overview of XRetarget.}
XRetarget uses link orientations rather than keypoint positions as posture references, so link positions adapt to the target robot.
(a) A semantic skeleton with 14 link correspondences relates the two robots.
(b) We transfer calibration-relative link orientations, height-scaled root displacements, and foot-contact timing.
(c) We fit these references by trajectory optimization under hard ground-clearance, self-collision, and joint-limit constraints.
Steps (b) and (c) run per window, and the solutions are then blended and repaired.
The example transfers a motion from G1 to W1, with the output enlarged for visibility.}
\label{fig:pipeline}
\vspace{-1mm}
\end{figure*}

%% file: sec/4_experiments.tex
\section{Experiments}
\label{sec:exp}
\input{tab/comparison}

\subsection{Experimental Setup}
\label{sec:exp_setup}
\paragraph{Data and robots.}
We use the Unitree-retargeted LAFAN1 dataset~\cite{harvey2020robust,unitree_lafan1}, which contains 40 motion sequences.
Since XRetarget transfers contacts only for the feet, we exclude the six fall-and-get-up sequences.
The remaining 34 motions cover walking, running, jumping, dancing, and fighting, with 131 to 273\,s each and 2.2\,h in total.
We consider six humanoid robots with heights from 0.93 to 1.83\,m and 22 to 31 joints: Unitree G1, H1-2, and H2, Booster K1, LimX Oli, and SpeedBot W1.
For G1 and H1-2, the source motions are those retargeted and curated by Unitree, which we call curated references.
For the other four robots, which have no curated data, we retarget the same human motions with UMR~\cite{cao2026unified}.
Retargeting every motion between all 30 directed robot pairs yields 1020 transfers at 30\,fps.

\paragraph{Baselines.}
We compare with GMR adapted to robot inputs (GMR-R2R)~\cite{araujo2026retargeting}, robot\_retargeter~\cite{robot_retargeter}, HHTools~\cite{human_humanoid_tools2026}, LocoMuJoCo~\cite{alhafez2023b}, and Copy, which transfers joint angles between joints of the same role.
We use released configurations where available; for robots a baseline does not support, we map its semantic roles to the robot model.
No method is tuned per motion, and all methods receive the same source motions and are evaluated on the same target models.
We exclude MERD~\cite{cao2026multi}, which has no public implementation.

\paragraph{Implementation details.}
XRetarget uses one set of parameters for all transfers.
It uses MuJoCo~\cite{todorov2012mujoco} robot models and solves each quadratic subproblem with Clarabel~\cite{goulart2026clarabel}.
On a single core of an Intel Xeon Platinum 8260, a 180-frame window takes a median of 77.8\,s, and the 1020 transfers take 1{,}564 core-hours in total.

\paragraph{Metrics.}
A frame fails if ground penetration or self-collision outside the permitted-contact pairs exceeds 1\,cm, or a joint exceeds its position limit.
A sequence is \emph{valid} if at most 10\% of its frames fail; a transfer without output is invalid.
Following OmniRetarget~\cite{yang2026omniretarget}, we report the duration and maximum depth of ground penetration and self-collision, where duration counts the frames with depth above 0.1\,mm.
For foot contact, we report the duration and maximum speed of foot skating during source stance, and the F1~\cite{cheynel2025reconform} between source and target contact labels~\cite{villegas2021contact}.
MPBPE is the root-relative mean per-body position error against the curated references, normalized by target height~\cite{xie2026kungfubot,villegas2021contact}; it is available for the 68 transfers between G1 and H1-2.
The link-orientation error~\cite{cao2026multi} is measured against the link-orientation references.
All metrics are averaged over sequences with equal weight; the supplementary material gives the remaining thresholds, aggregation rules, and the definition of jitter~\cite{ioannidis2026primoretarget}.

\subsection{Comparison with Baselines}
\label{sec:exp_main}
\input{fig/result_full}

As shown in \cref{tab:main}, XRetarget produces 1017 valid sequences out of the 1020 transfers, while the baselines produce 12 to 538.
The curated references themselves penetrate the ground in 38--47\% of frames, so a valid output must correct the source rather than reproduce it.
The baselines fit source-derived keypoint positions or copy joint angles.
As shown in \cref{fig:qualitative}, this places the hands inside the hips and the feet below the ground when link lengths differ.
robot\_retargeter and LocoMuJoCo produce the fewest valid sequences: both penetrate the ground in most frames, and LocoMuJoCo additionally exceeds the joint position limits in most of its outputs.
In contrast, XRetarget avoids these intersections and retains the source posture.

XRetarget also preserves the source contacts.
It reduces the foot-skating duration by more than half relative to the best baseline, with a comparable contact F1.
Moreover, it achieves the lowest MPBPE and link-orientation error without fitting keypoint positions.
Please refer to the supplementary material for per-pair results.

\subsection{Ablation Study}
\label{sec:exp_ablation}

We ablate XRetarget on the 204 transfers among G1, H1-2, and K1.
As shown in \cref{tab:ablation}, all variants keep the hard constraints and remain valid on almost all sequences, so we also count the sequences without any violating frame.

\paragraph{Link orientations \vs keypoint positions.}
Link-orientation references are more compatible with the hard constraints than keypoint position targets.
In the trajectory objective, we replace the link-orientation references with reference-skeleton positions as keypoint position targets (c), or add these targets to the full objective (d).
Variant (c) corresponds to fitting keypoint positions under the same hard constraints: no sequence remains free of violations, compared with 177 for the full method.
It also no longer retains the source posture, as shown by its much higher link-orientation error.
Variant (d) shows that the violations come from the position targets themselves, since adding them to the full objective still leaves few violation-free sequences and increases foot skating.
Fitting keypoint positions lowers $\Delta_{30}$, but at the expense of these violations.
Hard constraints alone are therefore not sufficient: the references must also be compatible with them, which supports using link orientations rather than keypoint positions as posture references.
\input{tab/ablation}

\paragraph{Foot support.}
The support term is responsible for preserving the source contacts.
Without it (e), the foot-skating duration increases more than fourfold, and the contact F1 drops markedly.
Link orientations and root displacements alone therefore do not determine when the feet stay in place.

\paragraph{Repair and constraints.}
The hard constraints account for the validity of the outputs, and repair removes most of the remaining violations.
When we further remove the ground, self-collision, and joint position constraints, ground penetration and self-collision occur in 75.90\% and 17.40\% of frames, while the link-orientation error changes by only 0.36$^\circ$.
The references alone thus do not prevent these violations, and enforcing the constraints barely affects posture.
Without repair (b), far fewer sequences are violation-free, while the contact and agreement metrics are almost unchanged.

\subsection{Motion Tracking Performance}
\label{sec:exp_downstream}
\input{tab/downstream}

We evaluate whether the transferred motions can serve as references for tracking policies.

\paragraph{Setup.}
We consider the transfers between G1 and H1-2, for which curated references are available.
For each target, we select 10 motions, two from each of the five motion categories, with lengths from 131 to 261\,s.
Following GMR~\cite{araujo2026retargeting}, we train one BeyondMimic policy~\cite{liao2026beyondmimic} per reference with the same settings, so that only the reference differs.
In addition to the baselines, we include the curated references of the target and the GMR results retargeted from the original human motions.
We report the success rate of completing the full motion in the three settings of \cref{tab:downstream}, and the tracking errors over the frames before termination~\cite{xie2026kungfubot}.
Please refer to the supplementary material for more details.
\input{fig/real_robot}

\paragraph{Results.}
As shown in \cref{tab:downstream}, XRetarget references achieve the highest success rates in sim and sim-dr among the retargeted references on both targets.
On G1, they also achieve the highest sim2sim success rate and the lowest tracking errors, close to the curated references.
On H1-2, their sim2sim success rate exceeds that of the curated references, with the lowest joint tracking error among all references.
LocoMuJoCo retargets through an intermediate human body without constraining the target joint angles, so its references exceed the joint position limits and yield large joint tracking errors.
Moreover, XRetarget references outperform the GMR results retargeted from human motions on both targets.
This indicates that existing robot motions are effective sources of reference motions.

\paragraph{Real-robot deployment.}
We deploy policies trained on XRetarget references on a physical Unitree G1 through the released deployment controller, without fine-tuning.
As shown in \cref{fig:real_robot}, the robot executes the same fight motion segment transferred from H1-2 and K1, and reaches consistent poses at the same moments.
Please refer to the supplementary material for more results.

\subsection{Generalization}
\label{sec:exp_capabilities}
\input{tab/human}

We further evaluate XRetarget with human source motions and with a different tracking method.

\paragraph{Human source motions.}
Although designed for robot-to-robot retargeting, XRetarget also outperforms human-to-robot methods on human source motions.
We retarget the SMPL-X bodies of the 34 LAFAN1 human motions to all six robots, and compare with GMR~\cite{araujo2026retargeting} and UMR~\cite{cao2026unified}.
As shown in \cref{tab:human}, XRetarget produces substantially more valid sequences than both methods, with the lowest violation durations, foot-skating duration, and MPBPE.
\input{tab/supermimic}
\paragraph{Different tracking method.}
The advantage of XRetarget references holds with a different tracking method.
We train SuperMimic~\cite{liao2026supermimic}, which learns a single policy for all motions through a differentiable world model, in contrast to the per-motion policies of BeyondMimic.
On G1, we train one policy per reference set on all 34 motions and evaluate it on the 10 motions of \cref{sec:exp_downstream}.
As shown in \cref{tab:supermimic}, all reference sets reach similar success rates, while XRetarget references achieve lower tracking errors than the other retargeted references from the same source.

%% file: tab/comparison.tex
\begin{table*}[t]
\centering
\caption{\textbf{Comparison with baselines.}
We evaluate 1020 transfers among six humanoid robots.
Valid is the number of valid sequences (\cref{sec:exp_setup}), and Dur.\ is the percentage of frames with violations or foot skating.
Depth is the median of per-sequence maximum depths, and Max speed is the mean of per-sequence maximum foot-skating speeds.
$^\dagger$MPBPE is evaluated on the 68 transfers with curated references.
Best and second-best results are in \textbf{bold} and \underline{underlined}.}
\label{tab:main}
\setlength{\tabcolsep}{4pt}
\resizebox{\textwidth}{!}{%
\begin{tabular}{@{}lrrrrrrrrrr@{}}
\toprule
Method
& \multicolumn{5}{c}{Kinematic Feasibility}
& \multicolumn{3}{c}{Contact Quality}
& \multicolumn{2}{c}{Reference Agreement} \\
\cmidrule(lr){2-6}
\cmidrule(lr){7-9}
\cmidrule(l){10-11}
&
\shortstack{Valid\\seq.\,$\uparrow$}
&
\shortstack{Ground pen.\\dur.\,[\%]\,$\downarrow$}
&
\shortstack{Ground pen.\\depth\,[mm]\,$\downarrow$}
&
\shortstack{Self-collision\\dur.\,[\%]\,$\downarrow$}
&
\shortstack{Self-collision\\depth\,[mm]\,$\downarrow$}
&
\shortstack{Foot skating\\dur.\,[\%]\,$\downarrow$}
&
\shortstack{Foot skating\\Max speed\,[cm/s]\,$\downarrow$}
&
\shortstack{Contact\\F1\,$\uparrow$}
&
\shortstack{MPBPE$^\dagger$\\{[\% height]}\,$\downarrow$}
&
\shortstack{Link-orient.\ err.\\{[$^\circ$]}\,$\downarrow$} \\
\midrule
HHTools
& \underline{538}
& \underline{29.90}
& \underline{51.64}
& \underline{10.20}
& 65.56
& 28.0
& \underline{60.6}
& 0.77
& 2.65
& 7.09 \\

GMR-R2R
& 204
& 56.01
& 71.81
& 19.91
& 86.49
& 20.1
& 63.2
& 0.84
& \underline{2.33}
& \underline{5.11} \\

Copy
& 200
& 55.61
& 109.50
& 20.48
& 90.25
& 46.2
& 76.3
& 0.65
& 3.44
& 11.39 \\

robot\_retargeter
& 18
& 76.72
& 100.26
& 14.65
& 82.06
& \underline{19.0}
& 131.7
& \underline{0.88}
& 2.52
& 10.60 \\

LocoMuJoCo
& 12
& 68.29
& 76.22
& 24.59
& \underline{59.75}
& 51.8
& 61.1
& 0.75
& 3.18
& 15.62 \\
\midrule
XRetarget
& \textbf{1017}
& \textbf{0.02}
& \textbf{0.05}
& \textbf{0.01}
& \textbf{0.00}
& \textbf{7.6}
& \textbf{48.5}
& \textbf{0.90}
& \textbf{2.27}
& \textbf{2.68} \\
\bottomrule
\end{tabular}}
\end{table*}

%% file: fig/result_full.tex
\begin{figure*}[t]
\centering
\includegraphics[width=\linewidth]{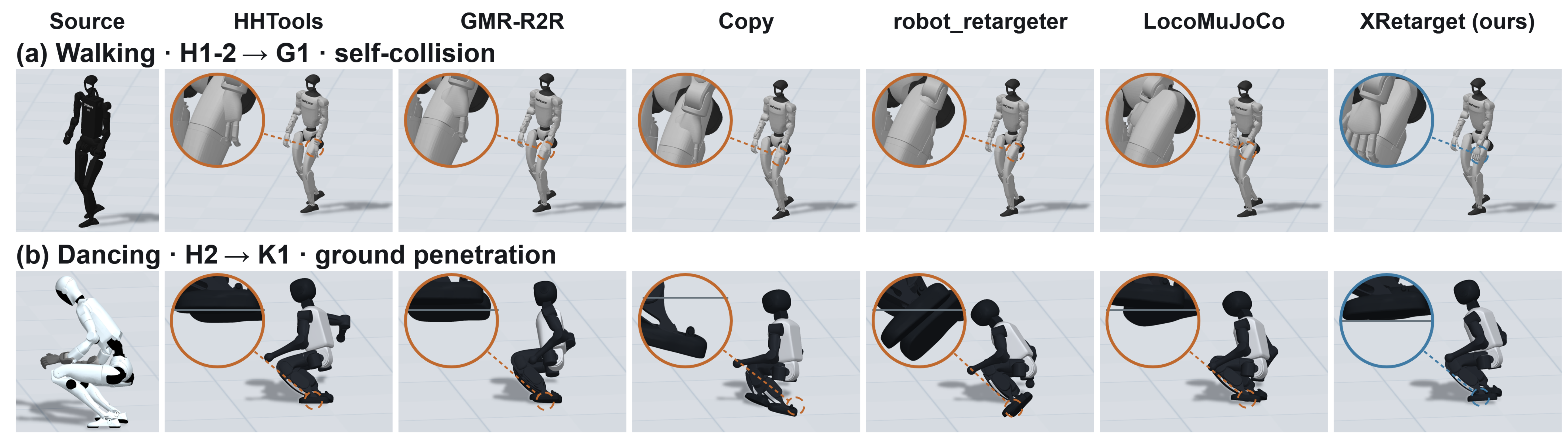}
\caption{\textbf{Qualitative comparison with baselines.}
Each row shows one source frame and the corresponding outputs of all methods.
Insets magnify (a) the hand and hip and (b) the feet; orange and blue mark outputs with and without penetration.}
\label{fig:qualitative}
\end{figure*}

%% file: tab/ablation.tex
\begin{table}[t]
\centering
\caption{\textbf{Ablation study.}
We evaluate on the 204 transfers among G1, H1-2, and K1.
Viol.-free is the number of sequences without any violating frame, and Ori.\ is the link-orientation error.
$\Delta_{30}$ is the mean difference between the 30-frame displacements of target keypoints and those of the height-scaled source.
Best and second-best results are in \textbf{bold} and \underline{underlined}.}

\setlength{\tabcolsep}{3pt}
\resizebox{\linewidth}{!}{%
\begin{tabular}{@{}lcccccccc@{}}
\toprule
 & \multicolumn{2}{c}{Sequences\,$\uparrow$} & \multicolumn{2}{c}{Violation dur.\,[\%]\,$\downarrow$} & \multicolumn{2}{c}{Contact} & \multicolumn{2}{c}{Agreement\,$\downarrow$} \\
\cmidrule(lr){2-3}\cmidrule(lr){4-5}\cmidrule(lr){6-7}\cmidrule(l){8-9}
Variant & Valid & Viol.-free & Ground & Self & Skate\,[\%]\,$\downarrow$ & F1\,$\uparrow$ & Ori.\,[$^\circ$] & $\Delta_{30}$\,[cm] \\
\midrule
(a) Full            & \textbf{204}    & \textbf{177}    & \underline{0.02} & \textbf{0.03}    & \underline{9.3} & \underline{0.919} & \underline{4.26} & 4.74 \\
(b) w/o repair      & \textbf{204}    & 55              & 0.17             & \underline{0.05} & 9.5             & \underline{0.919} & \underline{4.26} & 4.74 \\
(c) Positions only  & \underline{203} & 0               & 1.32             & 0.99             & \textbf{8.8}    & 0.912             & 12.80            & \underline{3.26} \\
(d) + positions     & \textbf{204}    & 18              & 0.41             & \underline{0.05} & 13.2            & \textbf{0.922}    & 6.36             & \textbf{3.24} \\
(e) w/o support     & \textbf{204}    & \underline{134} & \textbf{0.00}    & 0.07             & 39.7            & 0.690             & \textbf{3.92}    & 3.89 \\
\bottomrule
\end{tabular}}
\label{tab:ablation}
\end{table}

%% file: tab/downstream.tex
\begin{table}[t]
\centering
\caption{\textbf{Motion tracking performance.}
Success is the rate of completing the full motion in the training simulator without and with domain randomization (sim, sim-dr) and in BeyondMimic's MuJoCo deployment controller (sim2sim).
$E_{\mathrm{mpbpe}}$ and $E_{\mathrm{mpjpe}}$ are the body-position and joint-angle tracking errors, measured in sim against each policy's own reference.
Best and second-best results among the retargeted references are in \textbf{bold} and \underline{underlined}; the curated references are excluded.}
\label{tab:downstream}
\setlength{\tabcolsep}{3pt}
\resizebox{\linewidth}{!}{%
\begin{tabular}{@{}llrrrrr@{}}
\toprule
 & & \multicolumn{3}{c}{Success [\%] $\uparrow$} & \multicolumn{2}{c}{Error (sim) $\downarrow$} \\
\cmidrule(lr){3-5}\cmidrule(l){6-7}
Reference & Source & sim & sim-dr & sim2sim & \shortstack{$E_{\mathrm{mpbpe}}$\\[-1pt]$[\mathrm{mm}]$} & \shortstack{$E_{\mathrm{mpjpe}}$\\[-1pt]$[10^{-3}\,\mathrm{rad}]$} \\
\midrule
\multicolumn{7}{@{}l}{\emph{Target: G1}} \\
Unitree (curated)  & human & 99.9 & 94.8 & 100.0 & 26.2 & 555 \\
GMR                & human & 75.5 & 70.5 & 64.5 & 40.1 & 826 \\
\addlinespace[2pt]
GMR-R2R            & H1-2 & \underline{99.5} & \underline{93.1} & 88.5 & \underline{28.4} & \underline{612} \\
Copy               & H1-2 & 99.2 & \underline{93.1} & \underline{97.0} & 40.7 & 721 \\
robot\_retargeter  & H1-2 & 98.5 & 92.9 & 96.0 & 29.7 & 632 \\
HHTools            & H1-2 & 98.5 & 91.8 & \underline{97.0} & 30.1 & 636 \\
LocoMuJoCo         & H1-2 & 98.9 & 92.5 & 87.0 & 37.9 & 1928 \\
XRetarget          & H1-2 & \textbf{99.9} & \textbf{95.0} & \textbf{99.0} & \textbf{27.4} & \textbf{580} \\
\midrule
\multicolumn{7}{@{}l}{\emph{Target: H1-2}} \\
Unitree (curated)  & human & 100.0 & 90.3 & 75.0 & 40.6 & 613 \\
GMR                & human & 87.1 & 81.0 & 59.5 & 48.0 & 702 \\
\addlinespace[2pt]
GMR-R2R            & G1 & \textbf{100.0} & \underline{92.5} & \textbf{83.5} & 42.2 & 757 \\
Copy               & G1 & 86.4 & 77.7 & 66.5 & 53.6 & 661 \\
robot\_retargeter  & G1 & \textbf{100.0} & 92.2 & 70.5 & \textbf{38.3} & \underline{587} \\
HHTools            & G1 & \underline{98.8} & 89.9 & 79.5 & 40.7 & 593 \\
LocoMuJoCo         & G1 & 79.0 & 69.5 & 42.0 & 72.7 & 6350 \\
XRetarget          & G1 & \textbf{100.0} & \textbf{92.8} & \underline{82.5} & \underline{40.4} & \textbf{575} \\
\bottomrule
\end{tabular}}
\vspace{-1mm}
\end{table}

%% file: fig/real_robot.tex
\begin{figure}[t]
\centering
\includegraphics[width=\columnwidth]{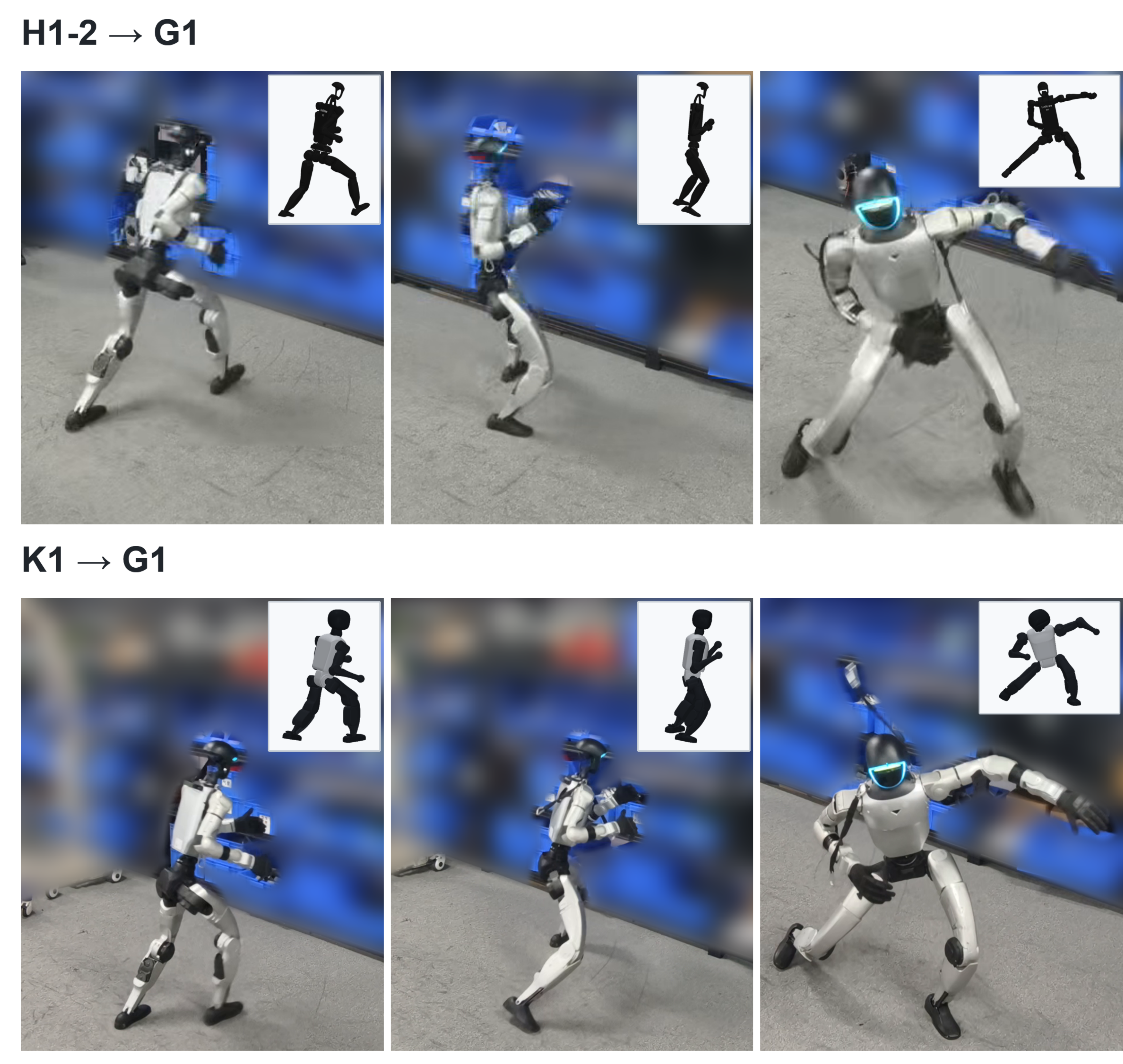}
\caption{\textbf{Real-robot deployment.}
A physical G1 executes the same fight motion segment transferred from H1-2 (top) and K1 (bottom).
Each column shows the same moment, and insets show the corresponding source poses, enlarged independently for visibility.}
\label{fig:real_robot}
\vspace{-1mm}
\end{figure}

%% file: tab/human.tex
\begin{table}[t]
\centering
\caption{\textbf{Retargeting human motions.}
Valid is the number of valid sequences out of 204.
All other metrics are averaged over the sequences returned by every method; XRetarget returns no output for one G1 sequence.
$^\dagger$Computed on G1 and H1-2.
Best and second-best results are in \textbf{bold} and \underline{underlined}.}
\label{tab:human}
\setlength{\tabcolsep}{3pt}
\resizebox{\linewidth}{!}{%
\begin{tabular}{@{}lrrrrrrrr@{}}
\toprule
 & Valid & Ground & Self & \multicolumn{2}{c}{Foot skating} & Contact & Jitter & MPBPE$^\dagger$ \\
\cmidrule(lr){5-6}
 & seq.\,$\uparrow$ & [\%]\,$\downarrow$ & [\%]\,$\downarrow$ & dur.\,[\%]\,$\downarrow$ & max speed\,[cm/s]\,$\downarrow$ & F1\,$\uparrow$ & [m/s$^3$]\,$\downarrow$ & [\% height]\,$\downarrow$ \\
\midrule
GMR & 155 & \underline{2.3} & 9.1 & \underline{29.0} & 122.4 & \underline{0.56} & 361 & 4.43 \\
UMR & \underline{172} & 45.4 & \underline{7.9} & 44.0 & \textbf{69.5} & \textbf{0.86} & \textbf{209} & \underline{3.09} \\
\midrule
XRetarget & \textbf{203} & \textbf{0.03} & \textbf{0.00} & \textbf{19.6} & \underline{71.0} & \textbf{0.86} & \underline{222} & \textbf{2.83} \\
\bottomrule
\end{tabular}}
\vspace{-3mm}
\end{table}

%% file: tab/supermimic.tex
\begin{table}[t]
\centering
\caption{\textbf{Motion tracking with SuperMimic on G1.}
Success is measured in the training simulator.
$E_{\mathrm{mpbpe}}$ [mm] and $E_{\mathrm{mpjpe}}$ [$10^{-3}$\,rad] are measured against each policy's own reference.
Best and second-best results among the retargeted references are in \textbf{bold} and \underline{underlined}; the curated references are excluded.}
\label{tab:supermimic}
\small
\setlength{\tabcolsep}{3pt}
\begin{tabular}{@{}llccc@{}}
\toprule
Reference & Source & Success\,[\%]\,$\uparrow$ & $E_{\mathrm{mpbpe}}\downarrow$ & $E_{\mathrm{mpjpe}}\downarrow$ \\
\midrule
Unitree (curated)     & human & 98.8 & 20.7 & 448 \\
\addlinespace[2pt]
GMR                   & human & \underline{99.9} & 25.4 & 542 \\
UMR                   & human & \textbf{100.0} & 26.6 & 525 \\
XRetarget  & human & \textbf{100.0} & 21.8 & \underline{445} \\
\addlinespace[2pt]
GMR-R2R               & H1-2  & \textbf{100.0} & \underline{21.5} & 460 \\
XRetarget             & H1-2  & \textbf{100.0} & \textbf{20.9} & \textbf{441} \\
\bottomrule
\end{tabular}
\vspace{-3mm}
\end{table}

%% file: sec/5_conclusion.tex
\section{Conclusion}
\label{sec:conclusion}

We presented XRetarget, a robot-to-robot motion retargeting method.
It uses calibration-relative link orientations and foot-contact timing as references, so that link positions adapt to the target robot under hard ground-clearance, self-collision, and joint-limit constraints.
Across 1020 transfers among six humanoid robots, XRetarget produces 1017 valid sequences, compared with 538 for the best baseline, with the lowest foot-skating duration and MPBPE.
Policies trained on XRetarget references achieve the highest success rates under domain randomization among the retargeted references on G1 and H1-2 and are deployed on a physical G1.
These results show that existing robot motions can serve as sources of reference motions for other humanoids, without the original human motions.
Moreover, the same formulation applies to human source motions, where it outperforms human-to-robot methods.

\paragraph{Limitations.}
Like existing retargeting methods, XRetarget is kinematic and leaves dynamic feasibility, such as balance and torque limits, to the tracking policy.
This work considers motions with foot contacts on flat ground, and transferring contacts with objects, terrain, or other body parts remains an interesting problem.
XRetarget generates reference motions offline for policy training, and real-time retargeting for teleoperation is left for future work.